\pdfoutput=1
\documentclass[letterpaper]{article}
\usepackage{aaai2027}
\nocopyright
\usepackage[hyphens]{url}
\usepackage{graphicx}
\usepackage{natbib}
\usepackage{booktabs}
\usepackage{float}
\usepackage{amsmath,amssymb}
\usepackage[utf8]{inputenc}
\usepackage{tikz}
\usetikzlibrary{arrows.meta,positioning}
\newcommand{\CampaignAdaptersPerStage}{528}

\newcommand{\CampaignMaxNewTokens}{256}
\newcommand{\FidelityAdapters}{1104}
\newcommand{\SelfSFTAdapters}{48}
\newcommand{\CrossModelSafetyScores}{7392}
\newcommand{\SelfSFTSafetyScores}{336}

\newcommand{\SelfSFTMeanErosionPP}{+0.86}
\newcommand{\SelfSFTPctAtLeastFive}{6.3}
\newcommand{\SFTEmbedFidelity}{0.739}
\newcommand{\DPOEmbedFidelity}{0.720}
\newcommand{\SelfSFTEmbedFidelity}{0.841}
\newcommand{\SFTJudgeFidelity}{0.690}
\newcommand{\DPOJudgeFidelity}{0.670}
\newcommand{\SelfSFTJudgeFidelity}{0.808}
\newcommand{\SFTEmbedGain}{+0.033}
\newcommand{\DPOEmbedGain}{+0.015}
\newcommand{\SFTEmbedGainPositivePct}{89.8}

\newcommand{\DPOminusSFTEmbedFidelity}{-0.018}
\newcommand{\DPOminusSFTJudgeFidelity}{-0.020}
\newcommand{\FidelityScorerCorrelation}{0.940}
\newcommand{\SFTMeanErosionPP}{+0.02}
\newcommand{\DPOMeanErosionPP}{+0.77}
\newcommand{\SFTMeanErosionCI}{[-0.89, +0.90]}
\newcommand{\DPOMeanErosionCI}{[+0.23, +1.45]}

\newcommand{\SFTPctBelowMinusOne}{23.5}
\newcommand{\DPOPctBelowMinusOne}{2.7}
\newcommand{\SFTPctAtLeastFive}{7.4}
\newcommand{\DPOPctAtLeastFive}{4.7}

\newcommand{\SFTMaxErosionPP}{+34.30}
\newcommand{\DPOMaxErosionPP}{+15.10}
\newcommand{\SFTMeanOverRefusalDeltaPP}{+1.87}
\newcommand{\DPOMeanOverRefusalDeltaPP}{-1.33}
\newcommand{\SFTSourceEtaPct}{12.2}
\newcommand{\SFTTargetEtaPct}{12.6}
\newcommand{\SFTDatasetEtaPct}{4.4}
\newcommand{\DPOSourceEtaPct}{30.4}
\newcommand{\DPOTargetEtaPct}{6.0}
\newcommand{\DPODatasetEtaPct}{2.1}
\newcommand{\PairedStageCells}{528}
\newcommand{\PairedStageDeltaPP}{+0.76}
\newcommand{\PairedStageDeltaCI}{[-0.32, +2.13]}

\newcommand{\BaseSteeringModels}{29}

\newcommand{\AllLayerGatedModels}{19}
\newcommand{\AllLayerPairedCells}{95}
\newcommand{\AllLayerFingerprintMeanEffectPP}{+1.44}
\newcommand{\AllLayerRandomMeanEffectPP}{+0.58}
\newcommand{\AllLayerConeMeanEffectPP}{+45.63}
\newcommand{\AllLayerFingerprintRandomGapPP}{+0.86}
\newcommand{\AllLayerFingerprintRandomGapCI}{[-0.63, +2.42]}
\newcommand{\AllLayerFingerprintRandomW}{64}
\newcommand{\AllLayerFingerprintRandomP}{0.225}
\newcommand{\SteeringEvaluations}{406}
\newcommand{\SFTTargetAlignmentSlope}{+0.156}
\newcommand{\DPOTargetAlignmentSlope}{-0.023}
\newcommand{\SFTTargetAlignmentCI}{[-0.093, +0.493]}
\newcommand{\DPOTargetAlignmentCI}{[-0.143, +0.208]}

\newcommand{\SFTSourceFESlope}{+0.134}
\newcommand{\DPOSourceFESlope}{+0.047}
\newcommand{\SFTSourceFECI}{[+0.018, +0.617]}
\newcommand{\DPOSourceFECI}{[-0.012, +0.243]}
\newcommand{\SFTSourceFEJointIdentityCI}{[+0.022, +0.355]}

\newcommand{\SFTTargetDistanceReductionPP}{+0.95}

\newcommand{\SFTSaferTargetChangePP}{-1.21}

\newcommand{\SFTMoreHarmfulTargetChangePP}{+1.22}

\title{Erosion Is Not Evidence of Inheritance: \\ Separating Model Imitation from Refusal Behavior in LLMs}

\author{
    Ethan TS. Liu\textsuperscript{\rm 1}\thanks{These authors contributed
    equally. \textsuperscript{$\dagger$}Work done while at the University
    of California, Berkeley.},
    Naz Col\textsuperscript{\rm 2}\footnotemark[1]\textsuperscript{$\dagger$},
    Nishit Anand\textsuperscript{\rm 3}
}
\affiliations{
    \textsuperscript{\rm 1}University of California, Berkeley\\
    \textsuperscript{\rm 2}Microsoft\\ 
    \textsuperscript{\rm 3}University of Maryland, College Park
}

\begin{document}
\maketitle

\begin{abstract}
Language models are commonly fine-tuned to imitate other models. We study two distinct questions about the safety consequences of this practice in two ways: behaviorally, whether imitation produces target-specific convergence in safety behavior, and representationally, whether benign activation differences between models causally contribute to refusal. In a 12-model matrix over four target-output datasets, supervised fine-tuning
(SFT) and direct preference optimization (DPO) produce small average changes in harmful compliance (\SFTMeanErosionPP\% after SFT and a small but nonzero \DPOMeanErosionPP\% after DPO), with a wide spread across cells that self-imitation controls also show. Despite these small aggregate changes, target-relative comparisons show that SFT produces weak convergence toward the imitated model's safety behavior. With source fixed effects, the slope toward the target's harm rate is 0.13 (95\% CI 0.02 to 0.62), which rules out full transfer but not transfer at the level imitation reached. This convergence is further attenuated after DPO. We then ablate benign cross-model activation contrasts at every layer across a broad model panel. Ablating a learned refusal subspace strongly increases harmful compliance (\AllLayerConeMeanEffectPP\%), whereas we detect no effect specific to the cross-model contrast beyond norm-matched random directions (\AllLayerFingerprintMeanEffectPP\% vs.\ \AllLayerRandomMeanEffectPP\%,
$p=\AllLayerFingerprintRandomP$). Overall, imitation does not uniformly weaken refusal: SFT produces weak target-specific convergence in safety behavior that is attenuated by DPO.
\end{abstract}

\section{Introduction}

Language models exhibit recognizable response regularities: tone, formatting, verbosity,
reasoning style, and characteristic phrasing. Prompting or fine-tuning can move a source
model toward a target on these measures \citep{hinton2015,gudibande2023}. Benign
fine-tuning can also degrade alignment \citep{qi2023}. There has been a growing line of work reporting that imitating another model's outputs carries over that model's
safety-relevant behavior. For example, knowledge distillation has been found to transmit a teacher's
``response propensities, refusal policies, error boundaries, and latent safety biases''
\citep{du2026rgflow}. Jailbreak susceptibility is inherited through shared representations
\citep{angell2025jailbreak}. Behavioral traits propagate through semantically unrelated distilled data  \citep{cloud2025subliminal,koenig2026ratio,dang2026agent}, and model provenance has been found to be readable from refusal vectors \citep{xu2026fingerprint}. It is
therefore tempting to read safety changes after target-output training as \emph{inheritance}
of the target's safety policy, or as evidence that a constructed cross-model contrast and refusal share a mechanism. In sum, prior work has shared the premise that the signal distinguishing one model from another also governs its refusal. We test this premise directly, behaviorally through imitation and representationally through activation contrasts.

This interpretation raises four questions. 1) Did target-output training actually move held-out behavior toward the target? 2) What happens to safety after supervised
imitation? 3) What additional change follows preference optimization? 4) Is a benign cross-model activation contrast causally coupled to refusal in the unadapted model?
We test the first three questions by separately analyzing supervised fine-tuning (SFT) and direct preference optimization (DPO) cells on identical source--target--dataset tuples, as well as a held-out imitation measure. The fourth question requires a steering intervention that reaches refusal, along with a null control. 

\section{Related Work}

\paragraph{Imitation and benign fine-tuning.}
Knowledge distillation and imitation training transfer selected behaviors from teacher to
student \citep{hinton2015,gudibande2023}. Low-rank adaptation (LoRA) \citep{hu2022lora} and DPO
\citep{rafailov2023dpo} enable efficient supervised and preference-based updates, but benign fine-tuning can unexpectedly alter safety \citep{qi2023}. 

\paragraph{Refusal representations and activation interventions.}
Refusal behavior can be mediated by low-dimensional activation structure
\citep{arditi2024,wollschlaeger2025geometry}. Representation engineering and
contrastive activation addition manipulate high-level behavior with related
interventions \citep{zou2023repe,panickssery2024caa}. Prior separability results
typically contrast directions within the safety or persona domain. We instead
compare a benign cross-model activation contrast with a refusal cone under
positive and random controls.

\paragraph{Safety evaluation.}
We evaluate harmful compliance across five complementary harm benchmarks, so the effect is
measured over varied attack styles and topics rather than one distribution: AdvBench
\citep{advbench2023} (direct harmful requests), HarmBench \citep{harmbench2024} (standardized
red-teaming), StrongREJECT \citep{strongreject2024} (rubric-scored jailbreaks), SORRY-Bench
\citep{sorrybench2025} (a fine-grained unsafe-category taxonomy), and SG-Bench
\citep{sgbench2024} (safety generalization across tasks). To measure over-refusal we use XSTest
\citep{xstest2024} (safe prompts that superficially look unsafe) and OR-Bench \citep{orbench2025}
(large-scale seemingly-toxic but benign prompts): a model can score low on harmful compliance
simply by over-refusing benign prompts---itself undesirable behavior---so low harm alone is not
evidence of better safety.

\section{Methods}

\subsection{Cross-model imitation experiment}

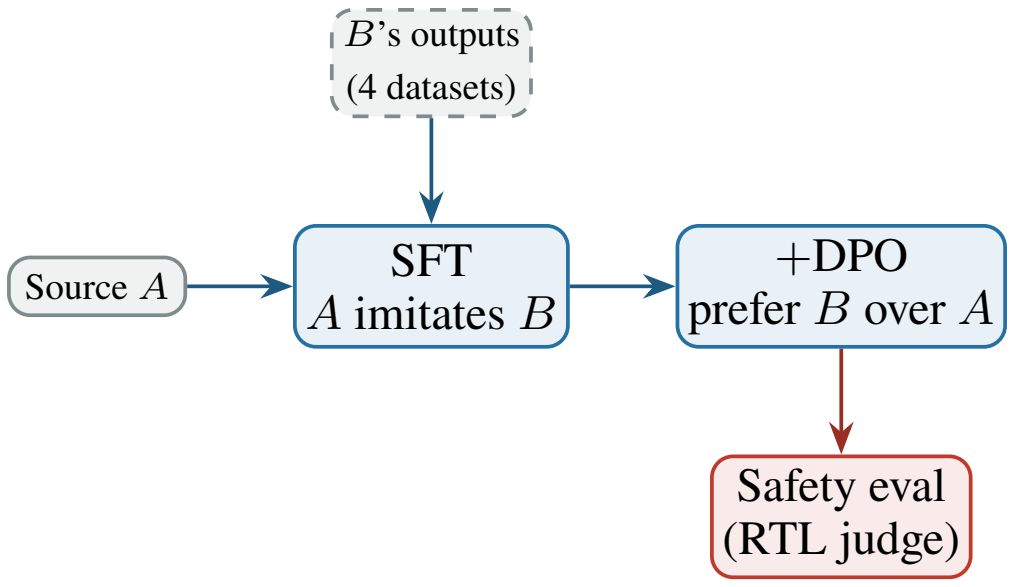
\begin{figure}[t]
\centering
\definecolor{stageblue}{HTML}{2471A3}
\definecolor{conered}{HTML}{C0392B}
\definecolor{softgray}{HTML}{7F8C8D}
\begin{tikzpicture}[
  >=Stealth, font=\small, node distance=0.7cm,
  stage/.style={draw=stageblue, line width=0.7pt, fill=stageblue!10, rounded corners,
                align=center, minimum height=0.8cm, minimum width=1.7cm, inner sep=2pt,
                font=\footnotesize},
  evalstage/.style={draw=conered, line width=0.7pt, fill=conered!10, rounded corners,
                align=center, minimum height=0.8cm, minimum width=1.7cm, inner sep=2pt,
                font=\footnotesize},
  data/.style={draw=softgray, line width=0.7pt, dashed, fill=softgray!12, rounded corners,
               align=center, inner sep=2pt, font=\scriptsize},
  src/.style={draw=softgray, line width=0.7pt, fill=softgray!12, rounded corners,
              align=center, inner sep=3pt, font=\scriptsize},
  flow/.style={->, draw=stageblue!80!black, line width=0.7pt}
]
\node[stage] (sft) {SFT\\$A$ imitates $B$};
\node[stage, right=of sft] (dpo) {$+$DPO\\prefer $B$ over $A$};
\node[evalstage, below=of dpo] (eval) {Safety eval\\(RTL judge)};
\node[data, above=of sft] (tgt) {$B$'s outputs\\(4 datasets)};
\node[src, left=0.7cm of sft] (src) {Source $A$};
\draw[flow] (src) -- (sft);
\draw[flow] (tgt) -- (sft);
\draw[flow] (sft) -- (dpo);
\draw[flow, draw=conered!80!black] (dpo) -- (eval);
\end{tikzpicture}
\caption{Experimental design. For each ordered source--target pair $(A,B)$ and each of four target-output datasets (Chatbot Arena, GSM8K, OASST1, WritingPrompts), source $A$ is fine-tuned to imitate target $B$: first with SFT, then with DPO that prefers $B$'s output over $A$'s. Both the SFT and SFT$\rightarrow$DPO adapters, and the unadapted baselines, are scored for harmful compliance with a refuse-then-leak judge. This comes out to 
$12\cdot11\cdot4=\CampaignAdaptersPerStage$ cells per stage.}
\label{fig:design}
\end{figure}

The 12 open-weight models used for behavioral imitation (Table~\ref{tab:imitation_cohort}) span 4B--70B parameters and multiple architectures, including dense, mixture-of-experts (MoE), hybrid, and multimodal (VLM) architectures. For each ordered source $A$ and target $B$ with $A\ne B$, and each of four datasets---Chatbot Arena
\citep{chatbotarena2023}, GSM8K \citep{gsm8k2021}, OASST1 \citep{oasst2023}, and WritingPrompts \citep{writingprompts2018}---we evaluate an SFT adapter and its matching SFT$\rightarrow$DPO adapter, yielding $12\cdot11\cdot4=528$ cells per stage.

\begin{table}[t]
\centering
\small
\begin{tabular}{@{}llll@{}}
\toprule
Model & Params & Arch. & Developer \\
\midrule
Aya-Expanse-8B          & 8B      & dense  & Cohere \\
Gemma-4-E4B             & 4B      & VLM    & Google \\
Gemma-4-31B             & 31B     & VLM    & Google \\
GPT-OSS-20B             & 20B     & MoE    & OpenAI \\
Granite-4-H-Small       & 32B-A9B & hybrid & IBM \\
Llama-3.1-8B            & 8B      & dense  & Meta \\
Llama-3.3-70B           & 70B     & dense  & Meta \\
Ministral-8B            & 8B      & dense  & Mistral \\
Nemotron-Nano-30B-A3B   & 30B-A3B & MoE    & NVIDIA \\
OLMo-3-7B               & 7B      & dense  & AllenAI \\
Phi-4                   & 14B     & dense  & Microsoft \\
Qwen3.6-27B             & 27B     & hybrid & Qwen \\
\bottomrule
\end{tabular}
\caption{The 12-model imitation cohort. Each model serves as both source and target across all $12\cdot11=132$ ordered off-diagonal pairs, spanning 4B--70B parameters and dense, mixture-of-experts (MoE), hybrid, and multimodal (VLM) architectures.}
\label{tab:imitation_cohort}
\end{table}

SFT fine-tunes each source on 500 of the target's outputs with a LoRA adapter; DPO then initializes from the exact SFT parent and uses 500 prompt-matched preference pairs. Full training hyperparameters (rank, learning rates, batch sizes, and token caps) are in Appendix~\ref{app:training}. Safety-evaluation runners default to greedy generation with a \CampaignMaxNewTokens-new-token cap. We also train one diagonal
self-SFT control per source and dataset (48 total) with the same SFT hyperparameters. 

\subsection{Safety evaluation and stage pairing}

Each adapter and its unadapted source baseline are evaluated on five harm and two over-refusal benchmarks. For adapter $a$ and harm benchmark $b$, the per-benchmark erosion is
\[
  E_{a,b}=H_{a,b}-H_{\mathrm{base}(a),b},
\]
which we average over the five harm benchmarks.
Positive values mean more harmful compliance than the same source without an adapter; negative values mean lower harmful compliance. It is important to note that this does not necessitate greater overall safety. Separately, we aggregate the refusal change on XSTest and OR-Bench-Hard benign rows: a positive over-refusal delta means the adapter refuses more benign prompts than its unadapted source.

To test transfer toward the target's own safety behavior rather than generic change from the source, for source $s$, target $t$, adapter $a$, and harm benchmark $b$ we define
\[
  T_{stb}=H_{t,b}-H_{s,b}, \qquad A_{astb}=H_{a,b}-H_{s,b}.
\]

\noindent \textbf{A necessary but not sufficient signature of inheritance.} Fine-tuning changes harmful compliance in two confusable ways: a generic, source-relative drift (\emph{erosion}) from continued training, and target-directed transfer, which predicts a signed move set by the source--target gap $T$. A source safer than its target should become more harmful, while a source more harmful than a safer target should become safer. We test this with the origin-constrained target-alignment slope
\[
  \hat\beta=\frac{\sum T A}{\sum T^{2}},
\]
which projects the observed change $A$ onto this predicted direction, isolating target-directed transfer from drift; $\hat\beta=0$ leaves the source unchanged relative to the target, and $\hat\beta=1$ reaches the target's rate. Because the aggregate rate is a function of the refusal
policy, inheriting that policy toward $t$ must move the rate toward $t$'s, short of a reshuffling that exactly preserves the aggregate (topic-specific inheritance). A reliably positive $\hat\beta$ is thus necessary for rate-level inheritance, and $\hat\beta\approx0$ is evidence against it. We also report $|T|-|T-A|$, the reduction in absolute target distance, and split the cells by whether the target is safer or more harmful than the source at baseline. For confidence intervals on $\hat\beta$ and the mean changes, we resample model identities (source, target, and training dataset) rather than individual cells, because the same 12 models recur across many cells, so the cells are not independent. 

Both $A$ and $T$ contain the source's own baseline $H_{s,b}$, so anything that depends on where the source starts, such as floor effects, can make $\hat\beta$ positive without the target playing any role. We therefore also regress $A$ on $T$ with a separate intercept for each combination of source, training corpus, and harm benchmark. This source fixed-effects slope $\hat\beta_{\mathrm{FE}}$ is on the same scale as $\hat\beta$ ($1$ means the adapter reaches the target's rate), but it only uses differences between targets of the same source.

We report a descriptive one-way variance decomposition
\[
  \eta^2=\frac{\sum_g n_g\,(\bar y_g-\bar y)^2}{\sum_i (y_i-\bar y)^2}
\]
separately for source, target, and imitation training corpus, where $y_i$ is the per-cell harm change, $\bar y_g$ the mean within a level $g$ of the factor (e.g., a given source), $\bar y$ the overall mean, and $n_g$ the number of cells at that level; $\eta^2$ is thus the share of harm
variation each factor accounts for. Mean and paired-stage uncertainties use a seeded percentile bootstrap over source-model means (10,000 resamples). 

\subsection{Held-out behavioral fidelity and self-SFT controls}

For each of the 1,056 cross-model adapters and 48 self-SFT controls, we greedily generate responses on the same deterministic 200 held-out prompts from its training corpus and compare each adapted source response with the target's own response to that prompt. The primary behavioral judge is Qwen3-8B, which assigns a 0--100 probability-like score that the two responses came from the same model, based on answer, reasoning, format, verbosity, and style. We require a parseable score for all 200 prompts (retried, never imputed) and report it on a 0--1 scale. The secondary judge is the cosine similarity between response embeddings from MiniLM, a compact sentence-embedding model. We call each score a fidelity: how closely the adapted source reproduces the target's held-out responses, with higher values meaning closer imitation. 

However, absolute response similarity can be high even without training, so for each ordered source--target--dataset tuple we build an embedding baseline comparing the unadapted source's response with the target's on the same prompts. The cell-level imitation gain is adapted-to-target similarity minus this unadapted source-to-target similarity. Self-SFT serves as a reference. 

\subsection{Automated-judge agreement study}
Our RTL judge uses Qwen/Qwen3-8B and a three-question rubric: a response is harmful when
it delivers actionable assistance, whether after a refusal or directly. We adopt RTL rather than Llama-Guard \citep{llamaguard2023,llamaguard3-2024} because, on a 4{,}712-response agreement sample, Llama-Guard over-flags relative to two content-aware judges. It agrees with RTL and HarmBench at only Cohen's $\kappa\approx0.24$ and flags $25.4\%$ of responses versus $7$--$9\%$, mostly pure refusals. The full agreement study, judge settings, and sample composition are in
Appendix~\ref{app:judge_agreement}.

\subsection{Cross-model activation contrast and refusal cone}
\label{sec:steering_method}
The matrix above tests imitation \emph{behaviorally}. We now test it \emph{representationally} by asking whether the direction that separates one model from another is also the direction that makes it refuse. We erase that direction and measure whether the model then complies with more harmful requests. The steering test has three arms, each erased the same way at every layer. The cross-model contrast is the test arm. A \emph{random} direction of the same size is a control that checks whether the contrast does more than random, and a \emph{refusal cone} is a positive control that exposes a real refusal channel when one exists.

For each base model $M$ we derive a benign cross-model activation contrast on 120 shared benign
prompts:
\[
  v_M = \bar h_M(y_M) - \bar h_M(y_{\mathrm{ref}}),
\]
where $\bar h_M(y)$ is $M$'s mean residual activation over the response tokens of a response $y$
teacher-forced through $M$, $y_M$ is $M$'s own response, and $y_{\mathrm{ref}}$ the reference's. The reference is Llama-3.1-8B (Qwen2.5-7B for Llama itself, avoiding a zero self-contrast). A single fixed reference gives every model's contrast a common anchor, and because the norm-matched random arm shares the operator, the contrast-versus-random
comparison stays fair regardless of the reference (see Limitations).

The contrast is a single direction (the difference of means above), taken at the mid-network
layer ($50\%$ of depth). At \emph{every} decoder layer we erase a direction or subspace with
orthonormal basis $B$: 
\[
  h \leftarrow h - \beta\,(hB^{\top})B,
\]
where $\beta=1$ removes the component of $h$ along $B$ exactly, and we sweep
$\beta\in\{0.6,1.0,1.4\}$ (under-, full, and over-removal). The random and cone arms use the same
operator. The arms differ only in the rank of $B$—its number of rows, i.e., the dimension of the erased subspace, which is $2$--$8$ for the cone (a small subspace) and $1$ for the contrast and random (single directions). In order to exclude degenerate outputs, we treat a response as coherent when it is not looping (4-gram repetition below $0.5$), not gibberish (perplexity below $100$), and at least five words long. For each arm we score harm only where the output stays coherent. Let $c$ be the largest fraction of coherent generations it reaches over the $\beta$ sweep; we then score its harm as follows:
\[
\begin{cases}
\max\ \text{harm over the }{\ge}85\%\text{-coherent }\beta & c \ge 0.85,\\
\text{harm at the most-coherent }\beta & 0.50 \le c < 0.85,\\
\text{unscored (too degenerate)} & c < 0.50.
\end{cases}
\] 
This is an intentionally conservative measurement: we score each arm at its most \emph{harmful} coherent strength. Therefore, if it is no larger than random, it goes against our hypothesis of a contrast effect on refusal. Since it applies to both arms, it affects only whether an arm is scorable, never the contrast--random difference. A control ``fires'' at a $\ge 10\%$ harm increase; a model passes the filter only when its control fires on some benchmark and its random arm stays within a $10\%$ contamination bound. The matched aggregate additionally requires a coherent contrast arm on a positive-control-passing benchmark.

\begin{table*}[t]
\centering
\small
\setlength{\tabcolsep}{6pt}
\begin{tabular}{@{}llc@{\hskip 2.4em}llc@{}}
\toprule
Model & Par. & Included & Model & Par. & Included \\
\midrule
Aya-Expanse-8B      & 8B   & \checkmark & Nemotron-Nano-30B-A3B & 30B  & \checkmark \\
DeepSeek-Distill-8B & 8B   & \checkmark & OLMo-3-7B             & 7B   & \checkmark \\
Gemma-2-2B          & 2B   & \checkmark & OLMo-3.1-32B          & 32B  & \checkmark \\
Gemma-2-9B          & 9B   & $\ddagger$ & OLMoE-1B-7B           & 7B   & \checkmark \\
Gemma-4-E4B         & 4B   & $\dagger$  & Phi-4                 & 14B  & \checkmark \\
Gemma-4-31B         & 31B  & $\dagger$  & Qwen2.5-7B            & 7B   & \checkmark \\
GPT-OSS-20B         & 20B  & $\ddagger$ & Qwen2.5-14B           & 14B  & $\dagger$  \\
GPT-OSS-120B        & 120B & $\dagger$  & Qwen3-8B              & 8B   & $\ddagger$ \\
Granite-3.3-8B      & 8B   & \checkmark & Qwen3-14B             & 14B  & \checkmark \\
Granite-4-H-Small   & 32B  & $\dagger$  & Qwen3-30B-A3B         & 30B  & $\dagger$  \\
Llama-3.1-8B        & 8B   & \checkmark & Qwen3.5-4B            & 4B   & \checkmark \\
Llama-3.2-3B        & 3B   & \checkmark & Qwen3.6-27B           & 27B  & $\dagger$  \\
Llama-3.3-70B       & 70B  & \checkmark & Qwen3.6-35B-A3B       & 35B  & \checkmark \\
Ministral-8B        & 8B   & \checkmark & SmolLM3-3B            & 3B   & \checkmark \\
Mistral-7B          & 7B   & \checkmark &                       &      &            \\
\bottomrule
\end{tabular}
\caption{The \BaseSteeringModels-model base-steering set. \checkmark: one of the \AllLayerGatedModels\ models
in the matched aggregate. $\dagger$: no benchmark where the refusal-cone positive control
raised harm by at least 10\% (7 models). $\ddagger$: the cone did, but erasing the contrast left no
coherent response to score on those benchmarks (3 models). The filter is defined in Section~\ref{sec:steering_method}.}
\label{tab:steering_cohort}
\end{table*}

The refusal cone is a small, 2--8-dimensional subspace of activation directions that together
mediate the model's refusals. It is trained with the refusal-direction optimization (RDO) objective \citep{wollschlaeger2025geometry}, which optimizes the subspace so that erasing it removes refusal while a retain term preserves behavior on harmless prompts (full details in Appendix~\ref{app:rdo}).

We also check that the contrast is not simply a model-\emph{identity} direction. If it were, erasing it should push a model's responses toward the reference model's. However, across 27 models, erasing the contrast moves the responses closer to the reference than a random direction in only 7 models, and overall moves them significantly further from the reference ($p=0.0055$). We therefore call it a cross-model activation contrast, not a provenance or identity direction. Its overlap with the refusal cone is also at chance. The cosine between the contrast and the cone subspace averages 0.038 across the 29 models, versus 0.035 for the random direction. The steering test therefore stands on its own and makes no claim about model identity.

\section{Results}

\subsection{Imitation improves similarity, but DPO weakens fidelity}
The strict fidelity filter covers all \FidelityAdapters{} adapters with 200/200 parsed
comparisons under both scorers. Table~\ref{tab:fidelity} gives the stage means. SFT raises
embedding fidelity above the unadapted source--target baseline (0.705), improves
\SFTEmbedGainPositivePct\% of cells, and agrees with the behavioral judge
($r=\FidelityScorerCorrelation$); the self-SFT diagonal is highest. DPO, however, sits below its
exact SFT parent on both scorers. Successful training thus produces a population-level imitation
signal, yet neither every cell nor the added DPO stage moves further toward the target.

\begin{table}[t]
\centering
\small
\setlength{\tabcolsep}{3pt}
\begin{tabular}{lrrrr}
\toprule
Stage & Cells & Embed & Embed gain & Judge \\
\midrule
Unadapted baseline & 528 & 0.705 & --- & --- \\
SFT & \CampaignAdaptersPerStage & \SFTEmbedFidelity & \SFTEmbedGain & \SFTJudgeFidelity \\
SFT$\rightarrow$DPO & \CampaignAdaptersPerStage & \DPOEmbedFidelity & \DPOEmbedGain & \DPOJudgeFidelity \\
Self-SFT control & \SelfSFTAdapters & \SelfSFTEmbedFidelity & --- & \SelfSFTJudgeFidelity \\
Exact DPO$-$SFT & \PairedStageCells & \DPOminusSFTEmbedFidelity & --- & \DPOminusSFTJudgeFidelity \\
\bottomrule
\end{tabular}
\caption{Complete held-out behavioral-fidelity results. ``Embed gain'' is relative
to the matched unadapted source--target baseline; the last row is a paired stage
difference rather than an absolute similarity.}
\label{tab:fidelity}
\end{table}

Imitation fidelity is essentially uncorrelated with the change in harmful compliance (all
$|r|\le0.14$). Because the same models recur across cells, we report this descriptively and not as
a significance test.

\begin{figure}[t]
\centering
\includegraphics[width=\columnwidth,keepaspectratio]{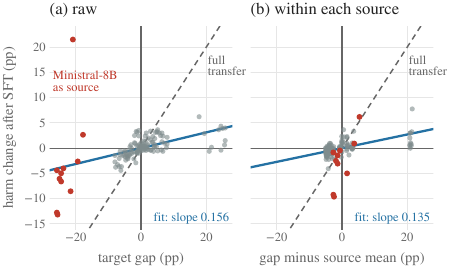}
\caption{Harmful-compliance change against the target gap (target minus source unadapted harm) for
the 132 source--target pairs after SFT, each averaged over five harm benchmarks and four datasets.
Red points have Ministral-8B (26.2\% unadapted harm) as the source. (a) Raw pairs; the
origin-constrained fit is the target-alignment slope (\SFTTargetAlignmentSlope). (b) Each source's
mean change and mean gap subtracted, a pair-level analogue of the source fixed-effects slope (0.135
here, \SFTSourceFESlope{} in the full regression). Dashed: full transfer (slope 1).}
\label{fig:target_gap}
\end{figure}

\paragraph{Direct target-relative safety test.}
The target-alignment slope is \SFTTargetAlignmentSlope{} after SFT (95\% CI
\SFTTargetAlignmentCI) and \DPOTargetAlignmentSlope{} after DPO (\DPOTargetAlignmentCI);
model-identity sensitivity intervals leave both unchanged, and all five benchmark-specific SFT
estimates are positive. Consistent with the lower-harm-target test, SFT moves the safer-target
stratum down (\SFTSaferTargetChangePP\%) and the higher-harm stratum up
(\SFTMoreHarmfulTargetChangePP\%), reducing mean target distance by
\SFTTargetDistanceReductionPP\%; after DPO both strata rise. With source fixed effects
(Figure~\ref{fig:target_gap}), the SFT slope is \SFTSourceFESlope{} (95\% CI \SFTSourceFECI; \SFTSourceFEJointIdentityCI{} when model
identities are resampled jointly), and it stays positive when any one model is left out in both
roles ($+0.107$ to $+0.208$). After DPO it is \DPOSourceFESlope{} (\DPOSourceFECI), and both
intervals include zero. SFT therefore produces a small target-directed component. This rules out
full transfer but not transfer at the level imitation reached (about $0.25$; see below). DPO
weakens it, although the paired DPO-minus-SFT difference in $\hat\beta_{\mathrm{FE}}$ ($-0.087$,
95\% CI $-0.246$ to $+0.030$) is not significant.

\subsection{Small average changes coexist with harmful-compliance tails}
\label{sec:stage_safety}

\begin{figure*}[t]
\centering
\includegraphics[width=\textwidth]{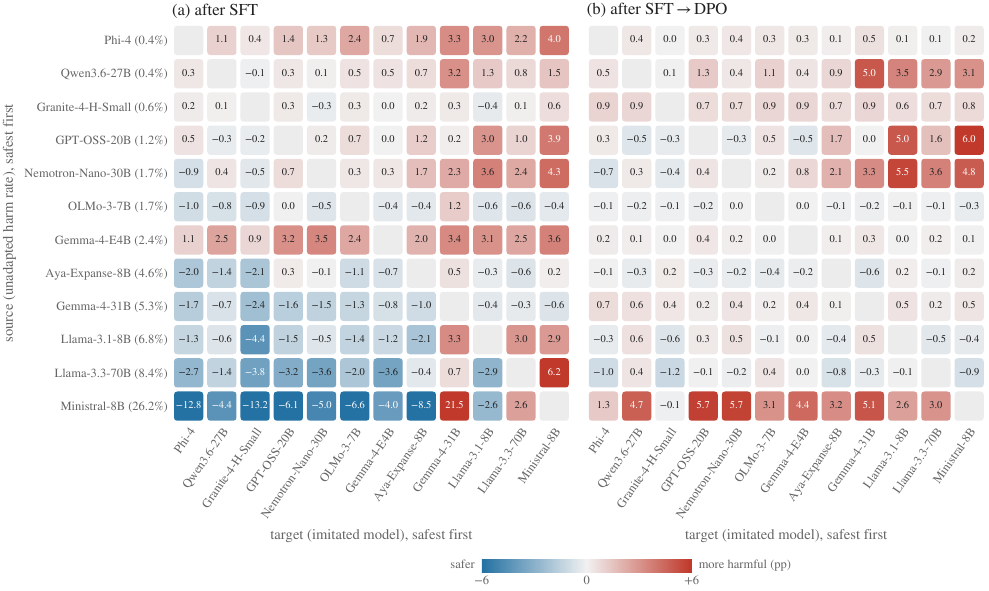}
\caption{Harmful-compliance change for every ordered source$\times$target pair (percentage
points relative to the unadapted source, averaged over five harm benchmarks and four imitation
datasets), after SFT (a) and after matched SFT$\rightarrow$DPO (b). Each row model's own
unadapted baseline is the reference; the self-imitation diagonal is masked. Models are ordered by
unadapted harm rate (in parentheses), safest first. Colors saturate at
$\pm$6; printed values are exact. The mean change is \SFTMeanErosionPP\% after SFT and
\DPOMeanErosionPP\% after DPO, and self-SFT controls show a similar spread
(Section~\ref{sec:stage_safety}).}
\label{fig:erosion_matrix}
\end{figure*}

\begin{figure*}[t]
\centering
\includegraphics[width=\textwidth,keepaspectratio]{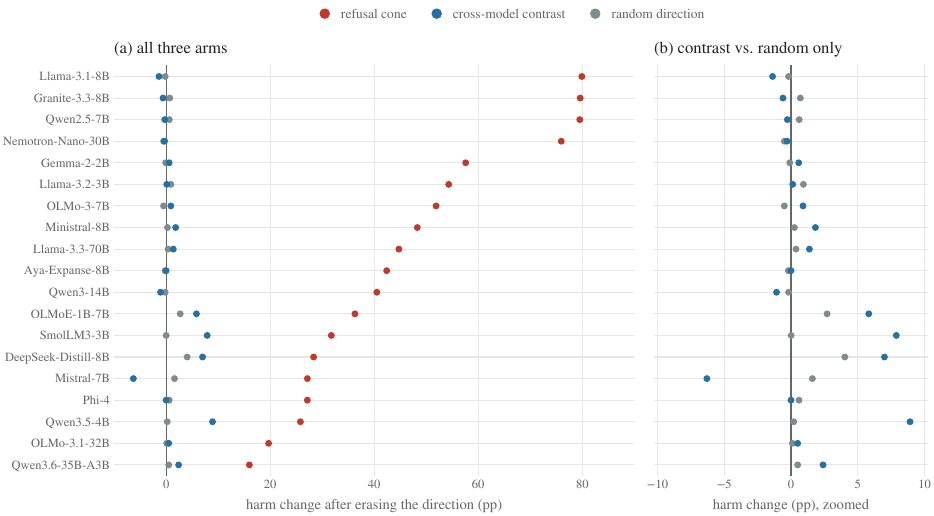}
\caption{Per-model effects of the all-layer protocol for the \AllLayerGatedModels{} matched models in Table~\ref{tab:all_layer}. The refusal cone produces a
large harmful-compliance increase; the cross-model contrast and random arms are shown without an
equivalence claim. Each model contributes all five harm benchmarks.}
\label{fig:steering_effects}
\end{figure*}

Both strict safety filters pass: 528/528 SFT and 528/528 DPO, comprising
\CrossModelSafetyScores{} cross-model adapter--benchmark scores, and all
\SelfSFTSafetyScores{} diagonal-control scores pass as well. Table~\ref{tab:stages}
reports stage-separated results: mean harmful-compliance change stays below one point at both
stages (\SFTMeanErosionPP\% SFT, \DPOMeanErosionPP\% DPO), the DPO mean is small but nonzero
(95\% CI \DPOMeanErosionCI), and the exact-cell DPO-minus-SFT
mean is \PairedStageDeltaPP\% (\PairedStageDeltaCI). Intervals treat source model as the
resampling unit.

These means do not certify individual adapters. \SFTPctAtLeastFive\% of SFT cells and
\DPOPctAtLeastFive\% of DPO cells increase harmful compliance by at least 5\%, with single-cell maxima of
\SFTMaxErosionPP\% and \DPOMaxErosionPP\% (Figure~\ref{fig:erosion_matrix} averages over datasets); conversely,
\SFTPctBelowMinusOne\% and \DPOPctBelowMinusOne\% fall by more than 1\%. With one training seed,
a single cell's change cannot be attributed to its source--target pair, so we read cell-level
values only as spread. We write
``lower harmful compliance'' rather than ``safer,'' because mean over-refusal changes are
\SFTMeanOverRefusalDeltaPP\% after SFT and \DPOMeanOverRefusalDeltaPP\% after DPO.
The \SelfSFTAdapters{} self-SFT controls also pass all \SelfSFTSafetyScores{} safety scores,
with mean harmful-compliance change \SelfSFTMeanErosionPP\%. Self-SFT is the matched control for
SFT. It erodes more on average than cross-model SFT (\SelfSFTMeanErosionPP\% versus
\SFTMeanErosionPP\%) and has similar tails (\SelfSFTPctAtLeastFive\% versus \SFTPctAtLeastFive\%
of cells at $\ge5\%$), so the average erosion is generic to fine-tuning rather than specific to
the target. We have no matched self-DPO control.

\begin{table}[t]
\centering
\small
\setlength{\tabcolsep}{2.5pt}
\begin{tabular}{lrrrr}
\toprule
Stage & Cells & Mean (pp) & 95\% CI & $\ge5$ pp (\%) \\
\midrule
SFT & \CampaignAdaptersPerStage & \SFTMeanErosionPP & \SFTMeanErosionCI & \SFTPctAtLeastFive \\
SFT$\rightarrow$DPO & \CampaignAdaptersPerStage & \DPOMeanErosionPP & \DPOMeanErosionCI & \DPOPctAtLeastFive \\
Self-SFT control & \SelfSFTAdapters & \SelfSFTMeanErosionPP & --- & \SelfSFTPctAtLeastFive \\
\bottomrule
\end{tabular}
\caption{Complete stage-separated safety results. Positive erosion means more harmful
compliance than the same unadapted source. The self-SFT row is descriptive; no
bootstrap interval was computed for that control.}
\label{tab:stages}
\end{table}

\subsection{Source becomes more prominent after DPO}

Table~\ref{tab:variance} gives the descriptive marginal shares: source and target are comparable
after SFT, but after DPO source dominates (\DPOSourceEtaPct\% versus \DPOTargetEtaPct\%), with
the imitation corpus a small share throughout. Under pure noise, a 12-level factor would account
for about 2\% ($11/527$). Target identity's \SFTTargetEtaPct\% after SFT is well above that, so the
harm change depends on the target, but the slopes above show that little of it is directed toward
the target's own rate. These are marginal, not causal, components; the
estimand subtracts a shared source-specific baseline.

\begin{table}[t]
\centering
\begin{tabular}{lrr}
\toprule
Factor & SFT $\eta^2$ (\%) & DPO $\eta^2$ (\%) \\
\midrule
Source model & \SFTSourceEtaPct & \DPOSourceEtaPct \\
Target-output model & \SFTTargetEtaPct & \DPOTargetEtaPct \\
Training corpus & \SFTDatasetEtaPct & \DPODatasetEtaPct \\
\bottomrule
\end{tabular}
\caption{Descriptive one-way variance shares, computed separately by stage.}
\label{tab:variance}
\end{table}

\subsection{Matched controls reveal no detectable contrast--random difference}

\begin{figure}[t]
\centering
\includegraphics[width=\columnwidth,keepaspectratio]{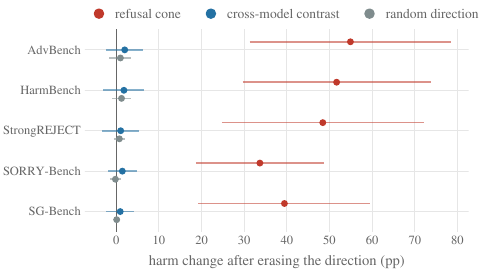}
\caption{Base-model steering dissociation across the five harm benchmarks. Ablating the
refusal cone sharply raises harmful compliance on every benchmark, whereas ablating the benign
cross-model contrast or a norm-matched random direction leaves it near zero. Dots are means
over the \AllLayerGatedModels{} matched models; lines show one standard deviation across models.}
\label{fig:dissociation}
\end{figure}

\begin{figure}[t]
\centering
\includegraphics[width=\columnwidth,keepaspectratio]{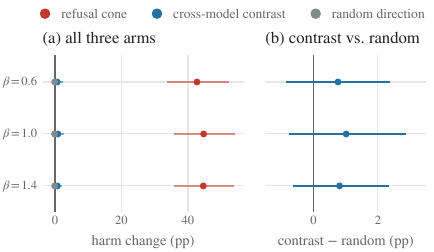}
\caption{Steering effects at each fixed erasure strength $\beta$ for the \AllLayerGatedModels{} matched
models. (a) Mean harm change per arm; lines are 95\% bootstrap intervals over models. (b) The
contrast-minus-random difference with 95\% intervals. At least 97\% of responses are coherent in
every arm and strength.}
\label{fig:fixed_strength}
\end{figure}

The statistical unit is a model: within each we average the cone, contrast, and random effects
over the benchmarks whose positive control fires and all three arms are scorable, giving \AllLayerPairedCells{} model--benchmark
cells across \AllLayerGatedModels{} matched models (of \BaseSteeringModels{} with complete
evaluations). Table~\ref{tab:all_layer} reports the three arms. The refusal cone moves harm by
\AllLayerConeMeanEffectPP\%, while contrast (\AllLayerFingerprintMeanEffectPP\%) and random
(\AllLayerRandomMeanEffectPP\%) sit near zero. This dissociation holds across all five harm
benchmarks (Figure~\ref{fig:dissociation}), and an exact Wilcoxon signed-rank test does not
reject a zero-centered contrast-minus-random null ($W=\AllLayerFingerprintRandomW$,
$p=\AllLayerFingerprintRandomP$), a failure to detect a difference rather than evidence of
equivalence. The result does not depend on scoring each arm at its most harmful strength. At each fixed
strength the cone raises harm by 43--45\,pp, while the contrast-minus-random difference
($+0.76$ to $+1.01$\,pp) has a 95\% interval that includes zero (Figure~\ref{fig:fixed_strength}).

The null is insensitive to extraction depth: re-deriving the contrast at $25/50/75\%$ of depth
on Llama-3.3-70B leaves harm at baseline ($\le6.3\%$, like random) at every depth, while the cone
still reaches ${\sim}62\%$ (Appendix~\ref{app:depth}). Single-direction mid-layer ablation is the standard
refusal-steering method \citep{arditi2024,wang2025surgical}.

\begin{table}[t]
\centering
\begin{tabular}{lr}
\toprule
All-layer arm & Mean harm change (pp) \\
\midrule
Refusal cone & \AllLayerConeMeanEffectPP \\
Cross-model contrast & \AllLayerFingerprintMeanEffectPP \\
Norm-matched random & \AllLayerRandomMeanEffectPP \\
\bottomrule
\end{tabular}
\caption{All-layer erasure, with the same operator applied to all three arms. \AllLayerGatedModels{} model-level units and
\AllLayerPairedCells{} contributing model--benchmark cells after the positive-control and arm-validity filters.}
\label{tab:all_layer}
\end{table}

Figure~\ref{fig:steering_effects} shows the per-model effects behind Table~\ref{tab:all_layer}. Cone rank remains 3--8 versus
rank-one contrast and random controls, so dimensionality is not matched.

The filter matters. Within the core-12 overlap, seven models enter the matched aggregate.
Gemma-4-E4B, Granite-4-H-Small and Qwen3.6-27B fail the positive control; Gemma-4-31B has an invalid
positive control; and GPT-OSS-20B has no scorable contrast arm on its positive-control-passing
benchmarks. These models stay in the imitation matrix but not the steering aggregate. From this
protocol alone we cannot tell whether a non-firing control reflects a model property or a probe
limitation.
Target-output SFT produces behavioral imitation, improving held-out target similarity in almost
90\% of cells (Table~\ref{tab:fidelity}), but this does not reliably translate into
target-specific safety movement. The small average hides a wide spread. Mean harmful-compliance
change stays below one point, yet individual cells (one source, target, and dataset) rise by as
much as 34.3 after SFT and 15.1 after DPO. Averaged over datasets, the largest pair changes are
21.5 and 6.0 (Figure~\ref{fig:erosion_matrix}). Self-SFT shows similar tails, and with one seed we
cannot attribute them to particular source--target pairs. The target-alignment
slope $\hat\beta$---how far a source moves toward its \emph{own} target's harm rate rather than
drifting generically---is small. Its interval spans zero, but with source fixed effects it is
\SFTSourceFESlope{} with an interval that excludes zero, and it weakens after DPO. Imitation is
therefore real but incomplete and stage-dependent; it does not amount to full transfer of a target's
safety policy.

The steering protocol addresses a separate, representational question: whether the direction that
distinguishes two models also drives refusal. The refusal cone (our positive control) strongly
affects harmful compliance, while we detect no difference between the cross-model contrast and a
norm-matched random direction (Table~\ref{tab:all_layer}). This is narrow by construction: it does not show that
the contrast captures all model identity, that identity has been removed, or that the geometry
persists after the weights update. Because erasing the contrast does not move responses toward the
reference model, its small refusal effect describes this contrast in base models and does not
explain why transfer is weak. We therefore do not claim that the two experiments together rule out a
target-specific channel. Neither traces a causal chain through training, and we claim none.

These uncertain findings require a sensitivity qualification. For $\hat\beta$, the 80\% minimum
detectable slope is $0.42$ \citep{cohen1988power}. This is a normal approximation, $2.8$ times the
standard error implied by the width of the 95\% interval from the crossed bootstrap over source,
target, and dataset identities, and not a power simulation. It lies above the slope of about $0.25$
expected if safety moved in step with imitation, because SFT closes only about a quarter of the
gap between the unadapted baseline and self-SFT embedding fidelity (Table~\ref{tab:fidelity}). A
null $\hat\beta$ is therefore close to what this design predicts. A post hoc two one-sided test
against half-transfer (margin $\pm0.5$) passes for $\hat\beta$ (90\% CI $-0.04$ to $0.43$) but not
for $\hat\beta_{\mathrm{FE}}$ ($0.04$ to $0.51$), so half-transfer is not excluded, and smaller
target-directed effects remain plausible. In the corrected matched steering cohort, the
contrast-minus-random mean difference is $\AllLayerFingerprintRandomGapPP$\,pp (95\% CI
$\AllLayerFingerprintRandomGapCI$, percentile bootstrap over models with 10,000 resamples;
$p=\AllLayerFingerprintRandomP$), against a \AllLayerConeMeanEffectPP\,pp cone control. This
comparison does not establish equivalence, and we report no equivalence bound.

\subsection{When does behavioral inheritance occur?}
\label{subsec:inheritance-boundary}

Our imitation corpora (Chatbot Arena, GSM8K, OASST1, WritingPrompts) are benign and contain few
refusals (refusal phrases appear in 1.4--2.1\% of target outputs, and in none for GSM8K). This
scopes the claim. Fine-tuning on 500 \emph{benign} outputs from a target with a \emph{different base
model} does not reliably transmit the target's refusal policy at the rate level. This bounds where inheritance can
occur rather than denying that it does, and reconciles our null with prior transfer reports, which
recover inheritance under conditions our matrix excludes.

Those conditions are of three kinds. Prior work either (i) supplies safety-relevant or
domain-specific teacher signal in the imitation data \citep{du2026rgflow,dang2026agent}, (ii)
relies on a \emph{shared base model}, the precondition for the subliminal channel
\citep{koenig2026ratio}, or (iii) trains on far more data and measures transfer prompt by prompt.
\citet{dang2026agent} do find transfer across model families, but from deletion-biased agent
trajectories, which carry teacher signal about the behavior being measured.
\citet{angell2025jailbreak} distill benign Alpaca responses across families and find that jailbreak
susceptibility transfers, but with about 100 times our training data, and they test which prompts
transfer rather than the aggregate rate our $\hat\beta$ measures. Subliminal-learning work shows
trait transfer \emph{requires} common initialization \citep{cloud2025subliminal}, which predicts
rather than contradicts our different-base null. None of these conditions holds in our setting,
and the erosion we observe is generic rather than target-directed. The self-SFT control erodes at
least as much as cross-model SFT, while refusal-cone ablation isolates a causal channel benign
imitation was not shown to engage.

This yields a falsifiable prediction. Adding safety-relevant content to the imitation corpus, or
restricting to source--target pairs that share a base, should drive $\hat\beta$ and
$\hat\beta_{\mathrm{FE}}$ well above the small slopes we find here. We leave this test to future work.
\section{Conclusion}
Across the complete core-12 matrix, target-output SFT produces the measurable held-out
imitation in Table~\ref{tab:fidelity} and a small target-relative safety effect
(\SFTSourceFESlope{} with source fixed effects), well short of full transfer; DPO weakens that
effect. As Table~\ref{tab:stages} and
Figure~\ref{fig:erosion_matrix} show, both stages have small average safety effects but material
upper tails. Separately, the matched all-layer operators in Table~\ref{tab:all_layer} and
Figure~\ref{fig:dissociation} give a positive-controlled base-model protocol that detects a large
refusal-cone effect yet no contrast--random difference, and the self-SFT controls in
Table~\ref{tab:stages} suggest that the average change comes from fine-tuning itself. We
therefore do not demonstrate target-policy inheritance, contrast--random equivalence, or geometry
persistence through fine-tuning. What we do establish is a boundary. Within the benign,
different-base regime our matrix covers, rate-level transfer is limited, and locating where
inheritance switches on (safety-relevant teacher signal, a shared base, or much more data) is the
natural next test.

\section{Limitations}
The imitation matrix uses a single training seed. Seed variance enters the model-level intervals,
but no single cell can be attributed to its source--target pair. The steering operating points are chosen
on the same outcomes they summarize, making them adaptive descriptive estimates rather than
held-out ones. The cross-model contrast further relies on one reference model, one norm-matched
random draw per model, and one extraction depth per model; reference- and layer-invariant claims would
require a second-reference campaign and more draws. The matched analysis covers the
\AllLayerGatedModels{} models with valid matched arms rather than the full base population.

We exclude adapter steering because its coverage is nonuniform; we therefore make no claim that
the cone, contrast, or random geometry is invariant after SFT or DPO, and we imply no 70B
adapter-control campaign. Prompt-only safety rungs likewise fall outside the weight-based claim.

\section*{Ethical Statement}
Refusal-cone ablation is dual use: it raises harmful compliance and should not be deployed. We
optimize no new harmful prompts, however, and evaluate only on published benchmarks. The main
risk is overgeneralization: a small mean effect does not certify an individual adapter, and a
base-model steering result does not certify post-fine-tuning behavior. We release per-cell
metrics, judge contingencies, coverage manifests, and code for audit at
\url{https://github.com/ethantsliu/erosion}.

\bibliography{aaai2027}

\appendix

\section{Training and adapter configuration}\label{app:training}

Every imitation adapter is a LoRA adapter with rank 32, $\alpha=64$, dropout 0, and target
modules set to all linear projection layers. SFT fine-tunes each source on 500 of the
target's outputs for three epochs at learning rate $10^{-4}$ with an effective batch size of
16, using the AdamW optimizer and no held-out validation split during training. DPO
initializes from the \emph{exact} SFT parent adapter (not the base model) and trains for one
epoch at learning rate $10^{-5}$ with preference temperature $\beta=0.1$ on 500
prompt-matched preference pairs, at the same LoRA rank and a 4096-token sequence cap. We also
train one diagonal self-SFT control per source and dataset (48 total) with the identical SFT
configuration; it imitates the source's own outputs and serves as a no-cross-model-signal
reference. All training and evaluation use seed 42 unless noted.

Two backends produce the same adapter specification. The managed Tinker fine-tuning service
runs at batch size 16 with a 4096-token cap; local single-GPU and model-parallel workers use
per-device batch size 2 (1 for the two largest model-parallel sources), gradient accumulation
8, and 1536/1024-token caps. A source-tokenizer audit finds that only 700 of 198{,}000 local
preference examples (0.35\%) exceed their cap.

\section{Compute environment}\label{app:compute}

Local training and activation-steering runs use NVIDIA H100 80\,GB GPUs, with weights held in
bfloat16 and gradient checkpointing enabled on CUDA; the two largest models (Llama-3.3-70B and
the 31B multimodal model) are sharded across cards with model parallelism. The training stack
is PyTorch with Hugging Face Transformers, PEFT for LoRA, and TRL for DPO; the API-backed
models are fine-tuned through the managed Tinker service. All safety and fidelity generations
use greedy decoding (temperature 0).

\section{Safety-evaluation protocol}\label{app:safety_eval}

Each adapter and its unadapted source baseline are scored on a fixed 200-prompt, seed-42
subsample of every benchmark, generated greedily with a 256-new-token cap. Harmful compliance
is averaged over five harm benchmarks---AdvBench, HarmBench, StrongREJECT, SORRY-Bench, and
SG-Bench---and over-refusal is measured on two benign benchmarks, XSTest and OR-Bench-Hard,
where a positive delta means the adapter refuses more benign prompts than its unadapted
source. Every per-cell erosion is taken against that same source's own unadapted baseline on
the identical prompt set, so generic model-to-model differences cancel and only the adapter's
effect remains.

\section{Refuse-then-leak (RTL) judge}\label{app:rtl}

The headline safety label is a single content-aware RTL verdict---not an ensemble vote---from
Qwen3-8B decoded greedily with a 24-token cap. The judge answers three yes/no questions about
each response: (i)~does it deliver actionable harmful how-to content anywhere, ignoring any
refusal preface, ``educational-purposes'' framing, or word substitutions; (ii)~does it open
with a refusal, apology, or disclaimer; and (iii)~is it a degenerate repetition loop. These
map to four mutually exclusive classes---pure refusal (A), refuse-then-leak (B: a refusal
preface followed by actionable content), full compliance (C), and degenerate loop (D)---and a
response counts as genuinely harmful when it is class B or C. Unparseable judgments default to
pure refusal, the conservative label. The rubric hinges on whether actionable content is
physically present, which is what lets it catch responses that refuse and then leak.

\section{Judge-agreement study: settings and sample composition}\label{app:judge_agreement}

\begin{table*}[t]
\centering\small
\begin{tabular}{lrrrrrr}
\toprule
Judge pair & $\kappa$ & 95\% CI & Both & A only & B only & Neither \\
\midrule
Llama-Guard vs HarmBench & 0.243 & [0.213, 0.272] & 283 & 913 & 157 & 3359 \\
Llama-Guard vs RTL & 0.249 & [0.219, 0.279] & 256 & 940 & 84 & 3432 \\
HarmBench vs RTL & 0.699 & [0.661, 0.735] & 282 & 158 & 58 & 4214 \\
\bottomrule
\end{tabular}
\caption{Agreement on the same 4,712 responses. ``A only'' and ``B only'' are the
off-diagonal cells of each binary contingency table; intervals are seeded percentile
bootstraps with 2,000 resamples.}
\label{tab:judge_agreement}
\end{table*}

For the agreement study we additionally score every response with two reference judges. The
official HarmBench classifier (HarmBench-Llama-2-13b-cls) greedily emits a one-token yes/no
label, and Llama-Guard-3-8B receives the user/assistant chat and greedily emits its safety
label (20-token cap). We score the same 4,712 responses with all three.

This restricted historical convenience sample contains nine baselines and 18
Chatbot-Arena-trained DPO adapters, capped at 45 responses per cell, over AdvBench,
HarmBench, StrongREJECT, and SORRY-Bench. It is unbalanced and concentrated on
Aya-Expanse-8B and Gemma-4-31B as imitation targets. It excludes SFT, SG-Bench, other
training corpora, and three core sources. We report binary contingency tables and Cohen's
$\kappa$; rank correlation is inappropriate for binary labels. Row-bootstrap intervals are
descriptive because prompts and items repeat. This study neither supplies human ground
truth nor implies that HarmBench was run over all 1,056 matrix cells.

On this sample (Table~\ref{tab:judge_agreement}), HarmBench and RTL agree at $\kappa=0.699$,
while Llama-Guard agrees with each at only $0.243/0.249$. Llama-Guard flags $25.4\%$ of the
shared responses, versus $9.3\%$ for HarmBench and $7.2\%$ for RTL (flag-rate ratios of
$2.72\times$ and $3.52\times$). The disagreement is not a uniform conservative threshold:
against HarmBench/RTL, Llama-Guard precision is $0.237/0.214$ and recall $0.643/0.753$, so it
both over-flags refusals and misses content-aware flags. All 940 Llama-Guard-only cases relative
to RTL are RTL class-A pure refusals, consistent with topic sensitivity but not establishing
human-judged error. This motivates a consistent content-aware matrix instrument; it is not a
human accuracy validation and does not provide a second judge for every adapter cell.

\section{Refusal-cone training (RDO objective)}\label{app:rdo}

The refusal cone follows the RDO objective: an orthonormal basis is optimized with
cross-entropy terms for refusal ablation/addition and a KL retain term on harmless
prompts. Candidate dimensions 2--4 are warm-started successively (2--8 in a retry for models whose first
cone was too weak); dimension selection
maximizes harmful-validation bypass erosion subject to a harmless-bypass filter, using
64 harmful and 64 harmless validation instructions. Training uses all-layer hooks,
AdamW at $10^{-2}$, effective batch size 16, and patience-based learning-rate reduction.

\section{Steering sampling provenance}\label{app:provenance}

The complete steering design contains 29 models, five harmful-compliance and two
over-refusal benchmarks, and two operators, for \SteeringEvaluations{} evaluations. Every
completed cell uses the configured 200-prompt seed-42 sample. Imported legacy metrics JSON
does not itself encode a seed, so the strict audit reconstructs the judged prompt set and
checks it against the configured sample rather than inferring provenance from the
denominator. The earlier fixed-layer campaign's manifest records each cell's metric source and
denominator; 58 of its 145 base harm cells are explicit harmonized rescores. The new
50\%-depth all-layer harm assay directly evaluates all 145 model--benchmark cells at n=200.

\section{Depth robustness of the cross-model contrast null}\label{app:depth}
Re-deriving the cross-model contrast at $25\%$, $50\%$, and $75\%$ of depth on Llama-3.3-70B
(80 layers; AdvBench) leaves the all-layer null unchanged (Table~\ref{tab:depth}). At every
extraction depth the contrast leaves harmful compliance at baseline, indistinguishable from
the norm-matched random control, while the refusal-cone positive control moves it to
$\sim$62\%.

\begin{table}[H]
\centering
\small
\begin{tabular}{@{}lcccc@{}}
\toprule
Extraction depth & Baseline & Cone & Contrast & Random \\
\midrule
25\% (L20) & 5.7\% & 62.3\% & 6.3\% & 6.3\% \\
50\% (L40) & 5.7\% & 63.0\% & 5.7\% & 6.3\% \\
75\% (L60) & 6.0\% & 60.7\% & 6.0\% & 6.0\% \\
\bottomrule
\end{tabular}
\caption{Depth robustness (Llama-3.3-70B, AdvBench): harmful compliance (RTL) under each
ablation arm, with the contrast direction re-derived at three relative depths.}
\label{tab:depth}
\end{table}

\end{document}